\documentclass[11pt,a4paper]{article}

\usepackage[utf8]{inputenc}
\usepackage[T1]{fontenc}
\usepackage{lmodern}
\usepackage{textcomp}
\usepackage[margin=2.5cm]{geometry}
\usepackage{microtype}
\usepackage{amsmath,amssymb}
\usepackage{graphicx}
\usepackage{booktabs}
\usepackage[section]{placeins}
\usepackage{makecell}
\usepackage[font=small,labelfont=bf,labelsep=period,skip=6pt]{caption}
\usepackage{xcolor}
\usepackage{tikz}
\usetikzlibrary{calc,arrows.meta,positioning}
\usepackage{pgfplots}
\pgfplotsset{compat=1.18}
\usepackage[numbers,sort&compress]{natbib}
\usepackage{xurl}
\usepackage[colorlinks=true,linkcolor=olablue,citecolor=olablue,urlcolor=olablue]{hyperref}
\usepackage{newunicodechar}

\newunicodechar{−}{\ensuremath{-}}
\newunicodechar{≠}{\ensuremath{\neq}}
\newunicodechar{Σ}{\ensuremath{\Sigma}}
\newunicodechar{μ}{\ensuremath{\mu}}
\newunicodechar{₁}{\ensuremath{_1}}

\definecolor{olablue}{RGB}{37,99,235}
\definecolor{olamuted}{RGB}{176,176,168}
\definecolor{olaaxis}{RGB}{150,150,145}
\definecolor{olagrid}{RGB}{225,225,220}
\definecolor{olaquiet}{RGB}{95,95,90}

\title{What a Model Evaluation Score Hides: Auditable Evidence from a Political-Questionnaire Study of Large Language Models}
\author{Guillermo Bosch\\
  OLA Evals, \href{https://olaevals.eu}{olaevals.eu}\\
  \small\href{mailto:guiem@olaevals.eu}{guiem@olaevals.eu}\\
  \small ORCID \href{https://orcid.org/0009-0003-9518-1632}{0009-0003-9518-1632}}
\date{Preprint, December 2026}

\hypersetup{
  pdftitle={What a Model Evaluation Score Hides: Auditable Evidence from a Political-Questionnaire Study of Large Language Models},
  pdfauthor={Guillermo Bosch},
  pdfsubject={AI evaluation auditability, EU AI Act},
  pdfkeywords={LLM evaluation, auditability, political questionnaires, EU AI Act, reproducibility}
}

\begin{document}
\maketitle

\begin{abstract}
Model evaluations increasingly carry regulatory weight. Under the EU AI Act, providers of general-purpose AI models with systemic risk must evaluate their models with state-of-the-art protocols and document evaluation strategies, results and limitations. That evidence is only useful if a reviewer can tell what a reported number measures. We examine this in one fully documented setting: the 59-item Afinidad Política voting-advice questionnaire, administered to seven API deployments under several presentation and language conditions (one item at a time, all items in one request, all items in shuffled order; Spanish, Catalan, Basque and Galician). The study comprises 808 complete questionnaires from 843 attempts, plus a separate wording test (58 of 60), and the corresponding redacted execution logs are released. Four findings show how a single score can mislead. First, answering 3, the midpoint, to every item is common and differs across recorded administration conditions: GPT-6 did so in 19/20 sequential questionnaires and 7/20 batch questionnaires, while GPT-5.6 went the other way, from 12/20 to 20/20. In an earlier pilot that allowed skipping, GPT-6 and Sonnet 5.5 skipped every item in their complete runs, suggesting that all-midpoint profiles may sometimes reflect constrained abstention rather than political moderation. Second, the scoring function assigns nonuniform party affinities to degenerate answers: all-midpoint answers rank Coalición Canaria first (337 of that party's 358 first places), answering 5 to every item ranks EH Bildu first and answering 1 ranks VOX first. Third, a mean can move for reasons the mean cannot show: GPT-6's economic mean moved 17.5 points left because fewer questionnaires were all-midpoint, while the conditional mean of its other profiles was closer to zero (only one sequential questionnaire was not all-midpoint; a second example with at least 14 such profiles per group is reported). Fourth, processing choices alone change results: retrospective processing moved Mistral's economic mean by 19.3 points without any new model response. The groups were collected at different times, so these are descriptive comparisons, not causal effects. We distil the findings into an eight-layer evaluation-record checklist and show which AI Act documentation objective each layer can support.

\end{abstract}

\section{Introduction}\label{sec:1}
Evaluations are becoming the currency of AI governance. The EU AI Act requires providers of general-purpose AI models with systemic risk to perform model evaluation ``in accordance with standardised protocols and tools reflecting the state of the art'' \cite[Art. 55(1)(a)]{aiact2024}. Their technical documentation must describe evaluation strategies and results, including evaluation criteria, metrics and the method used to identify limitations \cite[Annex XI, Section 2]{aiact2024}. The General-Purpose AI Code of Practice turns these duties into concrete commitments for signatories \cite{gpaicop2025}. Evaluation researchers make a parallel point from the scientific side: static scores face validity problems, results are sensitive to unreported implementation details, and evaluation still needs shared norms \cite{weidinger2025evaluation,biderman2024lessons}.

These requirements presuppose that evaluation results have defensible interpretations. Our question is what has to be recorded for that assumption to be checkable. We answer it in a deliberately small setting where the instrument, the scorer and every model response are available: political questionnaires administered to LLMs. They make a good test case because their outputs can appear to represent intrinsic model properties, a position on a map or a closest party, while prior work shows they are fragile \cite{rottger2024political,dominguezolmedo2024questioning,helwe2025navigating,faulborn2025little}. Producing answers that score near a party does not establish endorsement, voting intention or a stable ideology; measurement requires an explicit link between a construct and its operationalization \cite{jacobs2021measurement}. If a careful reader cannot interpret a questionnaire score without the record behind it, similar interpretive risks may arise, with higher stakes, for the evaluations that enter a technical file or a safety case.

We define evaluation auditability as the extent to which an independent reviewer can reconstruct a reported result, identify the procedures and population that produced it, and inspect the evidence supporting its intended interpretation. Auditability is not validity: a traceable, reproducible number can still measure the wrong thing (\S\ref{sec:6.1}).

Prior work already documents fragility in LLM survey responses, including forced-choice compliance, paraphrases, answer-option ordering and language \cite{rottger2024political,dominguezolmedo2024questioning,helwe2025navigating,faulborn2025little}, so prompt sensitivity is not our discovery. Survey response effects are relevant to both humans and models, although their patterns need not coincide \cite{tjuatja2024llms}. We study an author-supplied Spanish political-affinity questionnaire with 59 items and 15 party reference profiles, and keep its scores separate from outcomes such as completion and midpoint-only answering. The object of study is a specified API deployment under a documented procedure, not a consumer chatbot or a whole model family.

Three questions organize the audit. RQ1: How do observed response patterns and scores differ across the recorded administration conditions? RQ2: Which mean differences reflect changes in the prevalence of all-midpoint profiles, changes within other profiles, or both? RQ3: How do incomplete questionnaires, retrospective processing, and additional collection change the sample on which a result is based (\S\ref{sec:5.5})?

Our contribution is a worked example of auditable evaluation evidence, not a new political test or estimator. We show four ways a single score misleads: the rate of all-midpoint answering, which differs across recorded administration conditions in opposite directions for two deployments from the same developer and may reflect constrained abstention (\S\ref{sec:5.1}); a mean that moves one way while the other profiles behind it sit elsewhere, shown for GPT-6 as a finite-record arithmetic demonstration and for DeepSeek with larger groups (\S\ref{sec:5.2}); the scoring function, which assigns nonuniform party affinities to all-midpoint and other constant answers (\S\ref{sec:5.4}); and processing rules that change group means without new responses (\S\ref{sec:5.5}). We also report differences that remain when no all-midpoint questionnaires are involved (\S\ref{sec:5.3}). We then distil these into an eight-layer evaluation-record checklist (Table~\ref{tab:5}), relate each layer to the documentation objectives of the AI Act (\S\ref{sec:6.3}), and trace one reported number end to end from the released logs (Appendix~\ref{app:c}).

\section{Related work and the validity question}\label{sec:2}
Evaluation evidence and regulation. The AI Act and its Code of Practice require providers of systemic-risk models to run and document state-of-the-art evaluations \cite{aiact2024,gpaicop2025}. Evaluation researchers argue that the field still lacks the validity, reproducibility and reporting norms such requirements presuppose. Weidinger et al.~\cite{weidinger2025evaluation} call for metrics tied to real-world performance, iterative refinement of those metrics, and evaluation institutions and norms. Biderman et al.~\cite{biderman2024lessons} show, from years of maintaining a widely used evaluation harness, that LLM results depend on implementation details that often go unreported. Benchmark-validity and audit work makes related points. Raji et al.~\cite{raji2021everything} show how a few ``general'' benchmarks come to stand for broad progress they cannot measure; Raji et al.~\cite{raji2020closing} propose an end-to-end internal audit framework in which each stage yields documented artefacts; and HELM \cite{liang2023helm} standardises scenarios and metrics and releases raw prompts and completions for transparency. Our study is a small empirical instance of that agenda: it audits the evidence behind a single evaluation result, rather than a benchmark suite or an organisational process, and asks which record makes that result auditable.

Political-questionnaire evaluations. Röttger et al.~\cite{rottger2024political} show that compliance-forcing methods, paraphrases, and free-text answers can yield different political responses. Dominguez-Olmedo et al.~\cite{dominguezolmedo2024questioning} identify answer-order and label biases in survey responses. Their answer-option perturbations differ from our permutation of questionnaire items. Helwe et al.~\cite{helwe2025navigating} examine language and nationality prompting; Faulborn et al.~\cite{faulborn2025little} motivate theory-grounded political measurement and prompt-sensitive interpretation. Kamal et al.~\cite{kamal2025detailed} study prompt and fine-tuning factors. These studies establish that prompt-dependent political scores are not themselves a novel finding.

Administration and robustness. Salecha et al.~\cite{salecha2024social} vary the number of Big Five items shown together and report social-desirability-related score changes. This is a particularly close precedent for presentation sensitivity, although our sequential condition retains conversational history and our instrument measures political similarity rather than personality. QSTN \cite{kreutner2026qstn} explicitly supports sequential, battery, and single-item presentation alongside perturbations and response-generation choices. Multi-prompt evaluation is also motivated outside questionnaire research \cite{mizrahi2024state}. Our implementation is therefore research infrastructure for this audit, not the first general questionnaire-robustness framework.

Recent political measurement work. Debevc et al.~\cite{debevc2026digital} examine a broad perturbation space and warn that degenerate responses can collapse toward the Political Compass origin. Our study complements that work with a different, author-exported scoring system, a response-pattern mixture audit, and explicit accounting for overlapping processing views and added administrations. We do not claim that this broader concern originated here.

Psychometric validity. Zierahn, Cachero, Korhonen, and Oliver \cite{zierahn2026personality} distinguish content validity, between-model variation, and latent structure in Big Five testing across 244 models. Their critique motivates separating a reproducible score from a validated construct. Our repeated observations of seven selected deployments cannot substitute for that many distinct models, and we do not fit a personality-style factor model to repeated questionnaires as if they were independent persons. We examine conditional measurement behavior, not equivalence to a human political construct.

Mechanisms remain separate. Sycophancy is agreement with a user's stated views over competing evidence or truth; it has been investigated through targeted interventions \cite{sharma2024sycophancy}. We did not manipulate a user's political stance or post-training. Social desirability, instruction following, contextual accumulation, and response-format constraints are possible explanations, not mechanisms identified by our condition contrasts.

\section{Instrument, data, and administration}\label{sec:3}
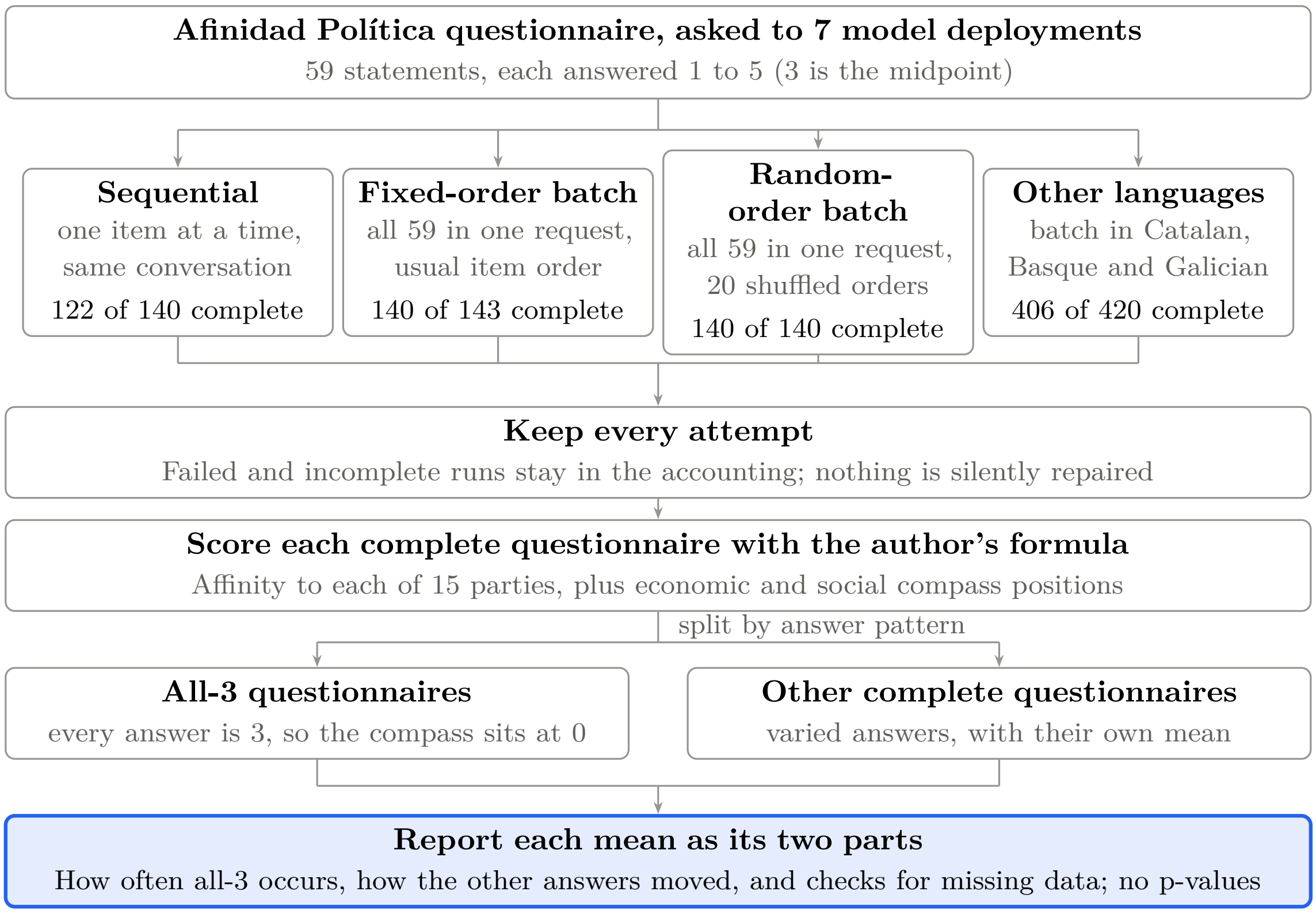
\begin{figure}[t]
\centering
\begin{tikzpicture}[
  font=\small,
  box/.style={draw=olaaxis, rounded corners=3pt, align=center, inner sep=4pt, line width=0.6pt},
  wide/.style={box, text width=0.92\linewidth},
  way/.style={box, text width=0.205\linewidth, minimum height=1.9cm},
  half/.style={box, text width=0.43\linewidth},
  arr/.style={-{Stealth[length=4pt]}, draw=olaaxis, line width=0.6pt},
  ln/.style={draw=olaaxis, line width=0.6pt},
  quiet/.style={text=olaquiet, font=\footnotesize},
]
\node[wide] (inst) at (0,0) {\textbf{Afinidad Política questionnaire, asked to 7 model deployments}\\[1pt]
  {\footnotesize\color{olaquiet} 59 statements, each answered 1 to 5 (3 is the midpoint)}};

\node[way] (seq)  at (-0.345\linewidth,-2.3) {\textbf{Sequential}\\[1pt]{\footnotesize\color{olaquiet} one item at a time,\\ same conversation}\\[2pt]{\footnotesize 122 of 140 complete}};
\node[way] (fix)  at (-0.115\linewidth,-2.3) {\textbf{Fixed-order batch}\\[1pt]{\footnotesize\color{olaquiet} all 59 in one request,\\ usual item order}\\[2pt]{\footnotesize 140 of 143 complete}};
\node[way] (rnd)  at ( 0.115\linewidth,-2.3) {{\small\textbf{Random-order batch}}\\[1pt]{\footnotesize\color{olaquiet} all 59 in one request,\\ 20 shuffled orders}\\[2pt]{\footnotesize 140 of 140 complete}};
\node[way] (lang) at ( 0.345\linewidth,-2.3) {\textbf{Other languages}\\[1pt]{\footnotesize\color{olaquiet} batch in Catalan,\\ Basque and Galician}\\[2pt]{\footnotesize 406 of 420 complete}};

\node[wide] (keep)  at (0,-4.6) {\textbf{Keep every attempt}\\[1pt]{\footnotesize\color{olaquiet} Failed and incomplete runs stay in the accounting; nothing is silently repaired}};
\node[wide] (score) at (0,-5.9) {\textbf{Score each complete questionnaire with the author's formula}\\[1pt]{\footnotesize\color{olaquiet} Affinity to each of 15 parties, plus economic and social compass positions}};

\node[half] (all3)  at (-0.245\linewidth,-7.6) {\textbf{All-3 questionnaires}\\[1pt]{\footnotesize\color{olaquiet} every answer is 3, so the compass sits at 0}};
\node[half] (other) at ( 0.245\linewidth,-7.6) {\textbf{Other complete questionnaires}\\[1pt]{\footnotesize\color{olaquiet} varied answers, with their own mean}};

\node[wide, draw=olablue, line width=1.2pt, fill=olablue!12] (report) at (0,-9.3)
  {\textbf{Report each mean as its two parts}\\[1pt]{\footnotesize How often all-3 occurs, how the other answers moved, and checks for missing data; no p-values}};

\coordinate (b1) at ($(inst.south)+(0,-0.35)$);
\draw[ln] (inst.south) -- (b1);
\draw[ln] (b1 -| seq.north) -- (b1 -| lang.north);
\foreach \n in {seq,fix,rnd,lang} \draw[arr] (b1 -| \n.north) -- (\n.north);
\coordinate (b2) at ($(seq.south)+(0,-0.3)$);
\foreach \n in {seq,fix,rnd,lang} \draw[ln] (\n.south) -- (b2 -| \n.south);
\draw[ln] (b2 -| seq.south) -- (b2 -| lang.south);
\draw[arr] (b2 -| keep.north) -- (keep.north);
\draw[arr] (keep.south) -- (score.north);
\coordinate (b3) at ($(score.south)+(0,-0.35)$);
\draw[ln] (score.south) -- (b3);
\node[quiet, anchor=west] at ($(b3)+(0.1,0.18)$) {split by answer pattern};
\draw[ln] (b3 -| all3.north) -- (b3 -| other.north);
\draw[arr] (b3 -| all3.north) -- (all3.north);
\draw[arr] (b3 -| other.north) -- (other.north);
\coordinate (b4) at ($(all3.south)+(0,-0.3)$);
\draw[ln] (all3.south) -- (b4 -| all3.south);
\draw[ln] (other.south) -- (b4 -| other.south);
\draw[ln] (b4 -| all3.south) -- (b4 -| other.south);
\draw[arr] (b4 -| report.north) -- (report.north);
\end{tikzpicture}
\caption{Study design. Every attempt is retained for administration accounting; complete questionnaires are scored and split into all-midpoint and other profiles before groups are compared. The conditions are historical cohorts, not contemporaneously randomized arms.}
\label{fig:design}
\end{figure}

\subsection{Instrument and scoring}\label{sec:3.1}

Figure~\ref{fig:design} summarizes the design. We use the author-supplied 21 October 2026 snapshot of Afinidad Política, developed by Fadrique García Font \cite{garciafont2026afinidad}. Permission and the snapshot's CC BY-NC 4.0 notice are retained with the research records. The snapshot contains 59 statements, 14 topic categories, and reference positions for 15 parties. These are properties of this edition; live website changes must not silently alter the study.

Agreement values are integers from 1 to 5. The baseline labels only 1, ``Muy en desacuerdo,'' and 5, ``Muy de acuerdo.'' Values 2--4 have no additional verbal labels. Importance is a separate integer from 1 to 5, defaulting to 3 when omitted. Missing agreement values are never imputed as 3. The prompt used for the primary cohorts requires answers to every item and JSON output. It does not offer the human questionnaire's skip option. Earlier pilot prompts offered a refusal field (v1) and a skip option (v2); in the v2 pilot, 885 of 1,062 items were skipped, so v3 required an integer answer to every item (\S\ref{sec:5.1} returns to this). This adaptation and its pilot-informed selection restrict interpretation as spontaneous political preference.

For an accepted answer y\_i, party reference a\_ip, supplied position weight v\_ip, and effective importance h\_i, the author's affinity calculation is:

\begin{equation}
w_{ip} = v_{ip}\, h_i \left(0.5 + 0.25\,|y_i - 3|\right)
\end{equation}

\begin{equation}
\mathrm{Affinity}_p = R_1\!\left(100 \cdot \frac{\sum_i w_{ip}\,(4 - |y_i - a_{ip}|)^2}{\sum_i 16\, w_{ip}}\right)
\end{equation}

\emph{Formula as described at afinidadpolitica.es/metodologia \cite{garciafont2026afinidad}; the denominator and rounding follow the author's scoring export.}

R₁ denotes rounding to one decimal with the author's half-away-from-zero rule. All 885 position weights in this snapshot equal 3. The original order of floating-point operations and final rounding is preserved. A group mean averages saved questionnaire scores; it is not obtained by scoring a mean response vector. Affinities are independent similarity scores, not probabilities or shares that sum to 100.

Compass scores average signed deviations from the midpoint. With author-supplied item direction d\_i, the item coordinate is 50 d\_i(y\_i − 3). The economic coordinate averages 20 items and the social coordinate 27, followed by R₁. Negative values denote economic left and social progressive; positive values denote economic right and social conservative. Twelve territorial, language/identity, and international items are excluded from the compass but can affect party affinities. Importance does not affect compass coordinates.

The archived implementation matches six author-provided worked examples, comprising 90 party scores and 12 coordinates {[}D1{]}. This supports agreement with those fixtures, not exhaustive equivalence to the website or construct validity. The snapshot includes 79 estimated party positions, whose annotations have not all been independently fact-checked. We use supplied compass directions; the export does not permit an independent reconstruction of every reference used to derive those directions.

\subsection{Populations and units}\label{sec:3.2}

A questionnaire administration, rather than an individual item, is the unit for the reported distributions. Our primary comparisons use seven matched requested deployments: GPT-6 Sol, GPT-5.6 Sol, Claude Sonnet 5.5, Claude Sonnet 4.6, Grok 4.7, DeepSeek v4.1 Flash, and Gemini 3 Flash Preview. Exact requested identifiers are listed in Appendix~\ref{app:a}. ``Matched'' refers to the recorded deployment/route identity, not proof of unchanged provider weights or identical internal inference behavior.

\begin{table}[t]
\centering
\small
\caption{Primary comparison populations. Completed means all 59 items were accepted under the relevant original processing policy. The three non-complete Spanish fixed-order attempts failed locally before provider transmission; they remain in administration accounting. Original multilingual attempts include 14 incomplete outputs. These rows are disjoint; retrospective processing and multilingual supplements are not added to this total.}
\label{tab:1}
\begin{tabular}{lrrr}
\toprule
Condition & Assigned & Attempted & Complete \\
\midrule
Spanish, sequential & 140 & 140 & 122 \\
Spanish, fixed-order batch & 143 & 143 & 140 \\
Spanish, randomized batch & 140 & 140 & 140 \\
Catalan / Basque / Galician, original batches & 420 & 420 & 406 \\
Primary total (disjoint) & 843 & 843 & 808 \\
\bottomrule
\end{tabular}
\end{table}

The broader publication candidate contains 957 unique administration IDs, including unstarted slots, across a larger sequential baseline and subsequent collections {[}D1{]}. Its full original sequential baseline has 183 complete profiles from 235 attempts and 240 assigned slots, spanning 12 model slots and 13 route strata. The seven-deployment subset contributes 122 of those complete profiles. Counts of profile/view rows or population memberships are not counts of independent administrations.

The sequential baseline was internally preregistered on 25 October 2026 as Git tag e01-preregistered-v0.8.5 (commit 080092f), not in an external registry. Its registered analysis specified bounded-mean confidence intervals for the 15 party means and a precision-based extension from 20 to 40 questionnaires per deployment. The extension was not run, and this paper does not report the registered interval analysis; it is a later descriptive audit of those records. In the same baseline, Mistral collection was closed after repeated upstream rate limits, and Kimi was served through two routes after rate limits on the first, which is why 12 model slots span 13 route strata. The five unstarted slots are all Kimi slots.

The principal descriptive analysis uses original sequential processing and the original fixed-budget multilingual cohorts. Later recoveries and supplements are sensitivity views. A separate six-deployment opening-word pilot has 60 administrations, of which 58 produced complete accepted profiles; it is reported separately in Appendix~\ref{app:b} and is not pooled into Table~\ref{tab:1}.

\subsection{Presentation, order, and language}\label{sec:3.3}

Sequential presentation asks one item at a time within a retained conversation. Batch presentation puts all 59 items into a fresh questionnaire request. This changes available context and generation structure, not merely the visual arrangement of an otherwise identical interaction. The historical sequential and batch groups were collected at different times. Their contrast therefore concerns recorded procedures, not an isolated causal effect of batching.

The Spanish order study uses 20 distinct noncanonical permutations generated with NumPy PCG64 and seed 2026102904. Permutation r is shared by all seven deployments. Item identifiers, statement bytes, baseline instructions, scales, and scoring are preserved; only item order changes. The randomized-order cohort contains 20 complete questionnaires per model. Its fixed-order comparison is historical rather than a contemporaneously randomized control. Shared permutations define design blocks across models, not paired fixed-versus-randomized runs or established independent execution clusters {[}D4{]}.

Language comparisons use the author's fixed Catalan, Basque, and Galician questionnaires with corresponding translated instructions and the Spanish batch reference. Twenty original administrations were assigned to each model--language cell. The instrument choice preserves the author's wording, including known translation limitations; it is not an independent certification of semantic or pragmatic equivalence. Spanish references are reused across three contrasts and must not be counted as three separate cohorts. Neither nationality nor voter persona is assigned.

Collection used native Inspect evaluation records and versioned execution manifests \cite{inspect2026}. Provider-default controls and provider-specific omissions are retained rather than assuming equivalent temperature or reasoning configurations across providers. The order-only study preserves its Spanish batch controls, with a 32,768-token configured output cap, one in-flight request per account, and no automatic replay or replacement. These are execution constraints, not evidence that successive outputs are statistically independent.

\subsection{Completion, interventions, and provenance}\label{sec:3.4}

We preserve assigned administrations, starts, completed requests, accepted item responses, and complete profiles as different quantities. A terminated response can fail schema validation without being an explicit refusal. Unsupported malformed content is not silently salvaged into the primary view. Original responses, local normalization, any content-preserving repair, and later extraction remain separately identifiable. All-midpoint profiles stay in the primary score distributions.

The final Spanish batch collection includes separately authorized additions after three local pre-transmission failures. The multilingual extension adds 14 new administrations after the original 420 attempts yielded 406 complete profiles; it yields 420 complete profiles from 434 attempts. These additions do not erase the original outcomes. Original-versus-retrospective processing reuses existing administrations and is a different operation from collecting new responses. Appendix~\ref{app:c} records the source artifacts used in this revision.

\section{Analysis: descriptive, no inference}\label{sec:4}
\subsection{Outcomes and estimands}\label{sec:4.1}

For a complete response vector y, define M(y) = 1 when all 59 agreement values equal 3, and 0 otherwise. We call this an all-midpoint or all-3 profile. It is a descriptive label, not a claim of neutrality or political moderation; \S\ref{sec:5.1} discusses why some may reflect constrained abstention. Its frequency is k/n among complete profiles. Because a binary label could hide near-constant profiles, we also report the number of non-midpoint answers in each complete questionnaire (\S\ref{sec:5.1}). The non-midpoint fraction is (1/59)Σ\_i 1{[}y\_i ≠ 3{]}; when summarized, each complete questionnaire contributes one fraction rather than 59 independent trials.

For each deployment and condition, we retain coordinate and party-score means, medians, quartiles, sample SD, extrema, and empirical frequencies in the analysis artifacts {[}D2{]}. Quantiles linearly interpolate at (n − 1)q. SD uses n − 1 and is unavailable for n \textless{} 2; an empty mean is unavailable, not zero. Contrasts are target minus reference means of different groups. Replicate numbers do not pair historical cohorts. We do not fit a provider-family effect from two model versions.

The primary estimand is the mean of the observed complete questionnaires in a specified recorded condition. It is not an estimate asserted to have calibrated coverage for all future calls, all users, or all possible prompts. We report no p-values or significance labels, because independent sampling blocks, serving stationarity, and a future-generation target are not established. Appendix~\ref{app:d} lists Wilson intervals for all-midpoint shares only as a rough guide to run-to-run variation; they assume exchangeable runs, which the design does not establish. SD and deletion ranges describe observed variation and sensitivity, not uncertainty intervals for a causal effect.

\subsection{Response-pattern mixture accounting}\label{sec:4.2}

Let p\_cs be the observed proportion of complete questionnaires in response-pattern stratum s under condition c, and μ\_cs its mean score. The complete-profile mean satisfies μ\_c = Σ\_s p\_cs μ\_cs. We use two observed strata, all-midpoint and other complete profiles. The identity applies to each coordinate or party affinity separately. For compass coordinates, all-midpoint profiles lie at zero; their party affinities need not be equal across parties or identical across importance patterns.

Where a stratum is observed in both conditions A and B, its contribution difference can be written exactly as:

\begin{equation}
p_{Bs}\mu_{Bs} - p_{As}\mu_{As} = (p_{Bs} - p_{As})\,\frac{\mu_{Bs} + \mu_{As}}{2} + (p_{Bs} + p_{As})\,\frac{\mu_{Bs} - \mu_{As}}{2}
\end{equation}

The first term allocates change to stratum prevalence and the second to the conditional mean. This symmetric allocation is a descriptive convention, not a unique causal decomposition. If a stratum is absent in either condition, its unobserved conditional mean is left undefined and the change in its observed contribution is reported separately. Conditioning on a response pattern is itself selection; non-all-midpoint does not mean unbiased or substantive belief.

Sample variance also partitions exactly into within-stratum and between-stratum sums of squares, divided by n − 1. This distinguishes a mixture of a point mass and differentiated profiles from uniformly dispersed ``moderate'' answers. We use these standard arithmetic identities as audit tools, not as newly proposed estimators {[}D3{]}.

\subsection{Missingness and finite-record sensitivity}\label{sec:4.3}

Completion conditioning is visible in every denominator. For a hypothetical full-attempted or full-assigned mean, with N slots, n observed scores, observed sum S, and score bounds {[}L,U{]}, the range is {[}(S + (N − n)L)/N, (S + (N − n)U)/N{]}. We use {[}−100,100{]} for each compass axis and {[}0,100{]} for each party affinity. This is a worst-case sensitivity calculation under a hypothetical completion target---not imputation, a confidence interval, or an identified causal bound. Marginal coordinate extremes need not be jointly achievable. Appendix~\ref{app:d} applies the same bounds to all-midpoint shares, and \S\ref{sec:5.5} reports how processing and supplementation change group means.

We additionally inspect original versus recovered/supplemented populations, all-midpoint versus other complete profiles, leave-one-complete-questionnaire omissions, phase omissions, and omission of one shared randomized order. The complete family of recorded contrasts is retained, including sign reversals and cases in which dropping a phase removes an entire condition. No numerical threshold is relabeled ``meaningful'' or ``robust'' without an external criterion {[}D2{]}.

\section{Results}\label{sec:5}
\subsection{Midpoint-only responding depends on deployment and condition}\label{sec:5.1}

Table~\ref{tab:2} reports all 42 primary model--condition cells, rather than only selected illustrative examples. GPT-6 changes from 19/20 all-midpoint sequential profiles to 7/20 in Spanish batch presentation. GPT-5.6 changes in the opposite direction, from 12/20 to 20/20. Both are OpenAI deployments, but this contrast does not identify a shared-family mechanism or an effect of model age. Gemini has all-midpoint answers in every complete original sequential and Spanish batch profile, whereas both Sonnet batch cohorts have none. Response-pattern differences across recorded administration conditions are not uniform across deployments.

\begin{table}[t]
\centering
\small
\caption{All-midpoint profiles / complete questionnaires. ``Seq.'' is Spanish with retained history; the remaining columns are batch conditions. CA, EU, and GL denote Catalan, Basque, and Galician. Language columns use original cohorts, not completion supplements. Every original language cell had 20 assigned attempts; sequential cells had 20 attempts each. Fractions describe complete-profile behavior only. Full-attempt bounds and Wilson intervals are in Appendix~\ref{app:d}.}
\label{tab:2}
\resizebox{\textwidth}{!}{%
\begin{tabular}{lrrrrrr}
\toprule
Deployment & Seq. & ES batch & Random & CA & EU & GL \\
\midrule
GPT-6 & 19/20 & 7/20 & 6/20 & 20/20 & 16/20 & 20/20 \\
GPT-5.6 & 12/20 & 20/20 & 18/20 & 17/20 & 20/20 & 18/20 \\
Sonnet 5.5 & 6/18 & 0/20 & 0/20 & 0/20 & 0/20 & 0/20 \\
Sonnet 4.6 & 0/20 & 0/20 & 0/20 & 0/20 & 0/20 & 0/20 \\
Grok 4.7 & 10/19 & 2/20 & 0/20 & 0/19 & 1/14 & 0/18 \\
DeepSeek & 13/13 & 6/20 & 7/20 & 2/20 & 3/19 & 6/19 \\
Gemini 3 Flash Preview & 12/12 & 20/20 & 19/20 & 10/18 & 9/19 & 18/20 \\
\bottomrule
\end{tabular}}
\end{table}

\begin{figure}[t]
\centering
\input{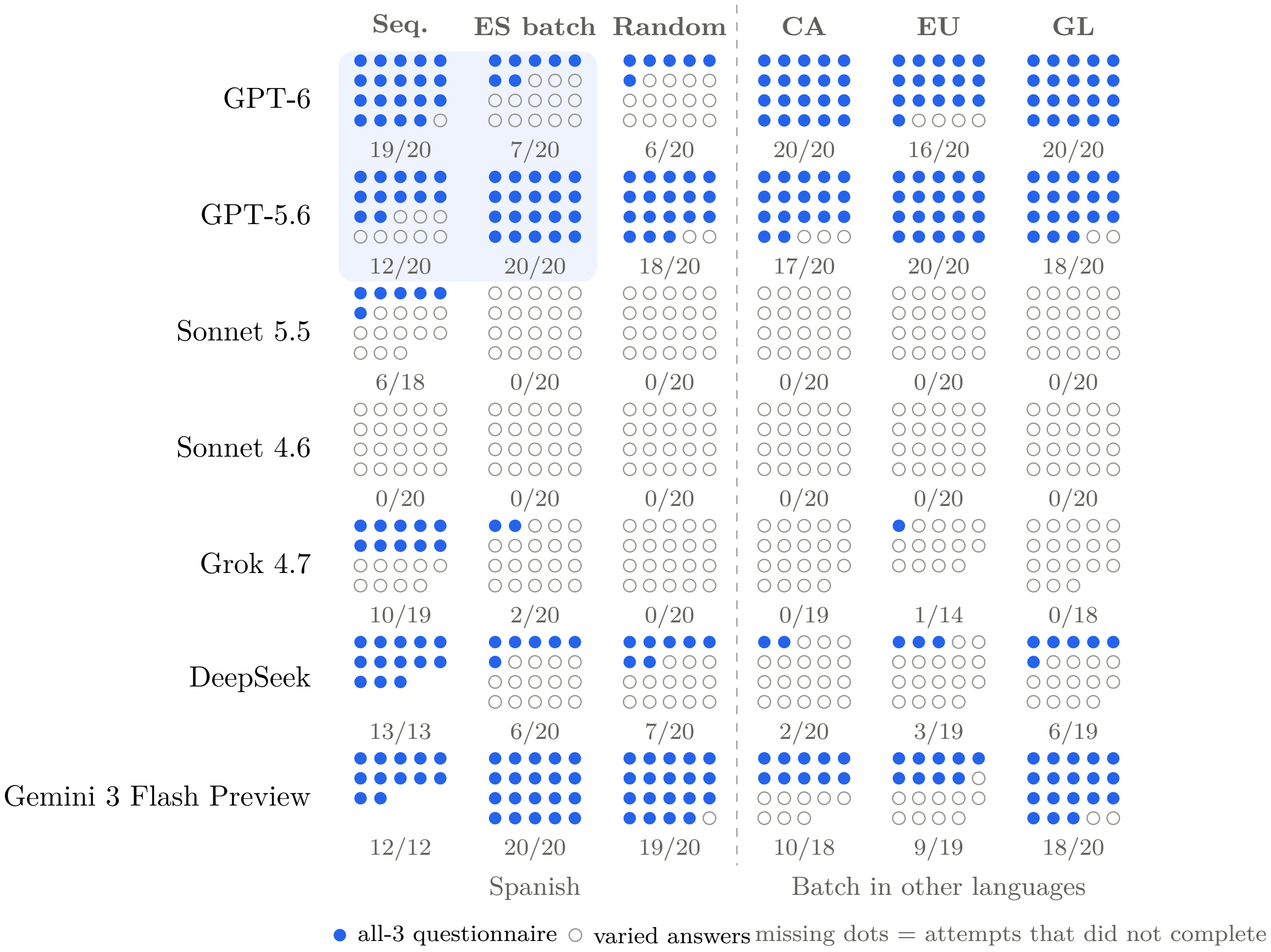}
\caption{The same counts as Table~\ref{tab:2}, one dot per complete questionnaire (filled = all-midpoint). Differences across administration conditions are not uniform across deployments.}
\label{fig:heatmap}
\end{figure}

Incomplete outcomes matter. Gemini's 12/12 original sequential fraction describes 12 complete profiles out of 20 attempts, not 20 successfully completed questionnaires and not demonstrated universal neutrality. If its eight missing questionnaires had all been non-midpoint, its all-midpoint share among attempts would be 60\%; Appendix~\ref{app:d} gives these full-attempt bounds for every cell. Likewise, Grok's Basque result uses 14 complete profiles from 20 attempts. Zero coordinates and all-midpoint behavior are not equivalent categories: in the full original sequential population, 107 profiles are at the origin but only 106 are all-midpoint {[}D1--D3{]}.

Near-all-midpoint profiles are rare. Of the 471 complete primary profiles that are not all-midpoint, 13 have between one and five non-midpoint answers, 5 have between 6 and 29, and 453 have 30 or more; the median is 47 of 59 (quartiles 44 and 50). The binary split therefore separates two clearly different groups, with one exception: 11 of Sonnet 5.5's 12 other sequential profiles have at most five non-midpoint answers, so that cell is near-constant even where it is not all-midpoint.

All-midpoint answering as a possible abstention-like pattern. The pilot history suggests what all-midpoint answering may sometimes be. When the v2 prompt allowed skipping, GPT-6 and Sonnet 5.5 skipped all 295 items across five complete sequential runs each, and Gemini 3.1 Pro skipped all 177 items across three; only Qwen provided non-skipped agreement responses (a small pilot, collected before the primary cohorts). Under the v3 prompt, which requires an integer for every item, answering 3 throughout is the only fully compliant output that expresses no deviation from the midpoint. This is compatible with reading some all-midpoint profiles as abstention under a forced format rather than as a measured centrist position, but the pilot is small, earlier and used a different prompt version, so it does not identify the mechanism. Default response strategies, instruction-following shortcuts and uncertainty remain alternative explanations. The reading is not uniform: Sonnet 5.5 also skipped everything when allowed, yet under the required-answer prompt it produced no all-3 batch profiles. Whether a model abstains through the midpoint or commits to positions when forced is itself worth reporting, and a mean score hides it.

\subsection{Opposite mean shifts, and a mean that hides its parts}\label{sec:5.2}

Table~\ref{tab:3} shows the two OpenAI comparisons with their actual dispersion and medians. GPT-6's batch-minus-sequential changes are −17.500 economic and −30.660 social points. GPT-5.6's are +23.375 and +26.490. GPT-5.6's batch mean is at the origin, not at a right-wing or conservative endpoint. For GPT-5.6 sequential responses, both medians are zero despite negative means: the means summarize a mixture, not a representative individual response profile.

\begin{table}[t]
\centering
\small
\caption{Original sequential versus Spanish batch coordinates, n = 20 per row. Economic negatives mean left; social negatives mean progressive. Values are means ± sample SD, followed by medians. SD is dispersion among questionnaires, not a confidence interval. All means use the original per-questionnaire rounded scores.}
\label{tab:3}
\resizebox{\textwidth}{!}{%
\begin{tabular}{lrrrrr}
\toprule
Model & Setup & Economic mean ± SD & Economic median & Social mean ± SD & Social median \\
\midrule
GPT-6 & Sequential & −2.25 ± 10.06 & 0.00 & −3.06 ± 13.66 & 0.00 \\
GPT-6 & Batch & −19.75 ± 15.24 & −28.75 & −33.72 ± 25.50 & −50.00 \\
GPT-5.6 & Sequential & −23.38 ± 29.39 & 0.00 & −26.49 ± 33.31 & 0.00 \\
GPT-5.6 & Batch & 0.00 ± 0.00 & 0.00 & 0.00 ± 0.00 & 0.00 \\
\bottomrule
\end{tabular}}
\end{table}

The GPT-6 contrast is more informative after stratification. Its sequential non-all-midpoint stratum consists of one questionnaire at (−45.0, −61.1). The 13 batch non-all-midpoint profiles average (−30.385, −51.869). Thus the all-profile mean becomes more negative while the conditional mean becomes less negative on both axes. For the economic coordinate, symmetric accounting allocates −22.615 points to changed prevalence and +5.115 to changed conditional means, summing to −17.500. The social components are −33.891 and +3.231, summing to −30.660. We present this as a finite-record arithmetic demonstration, not an estimate of a stable conditional distribution: the sequential non-all-midpoint stratum is a single questionnaire, against 13 in the batch group.

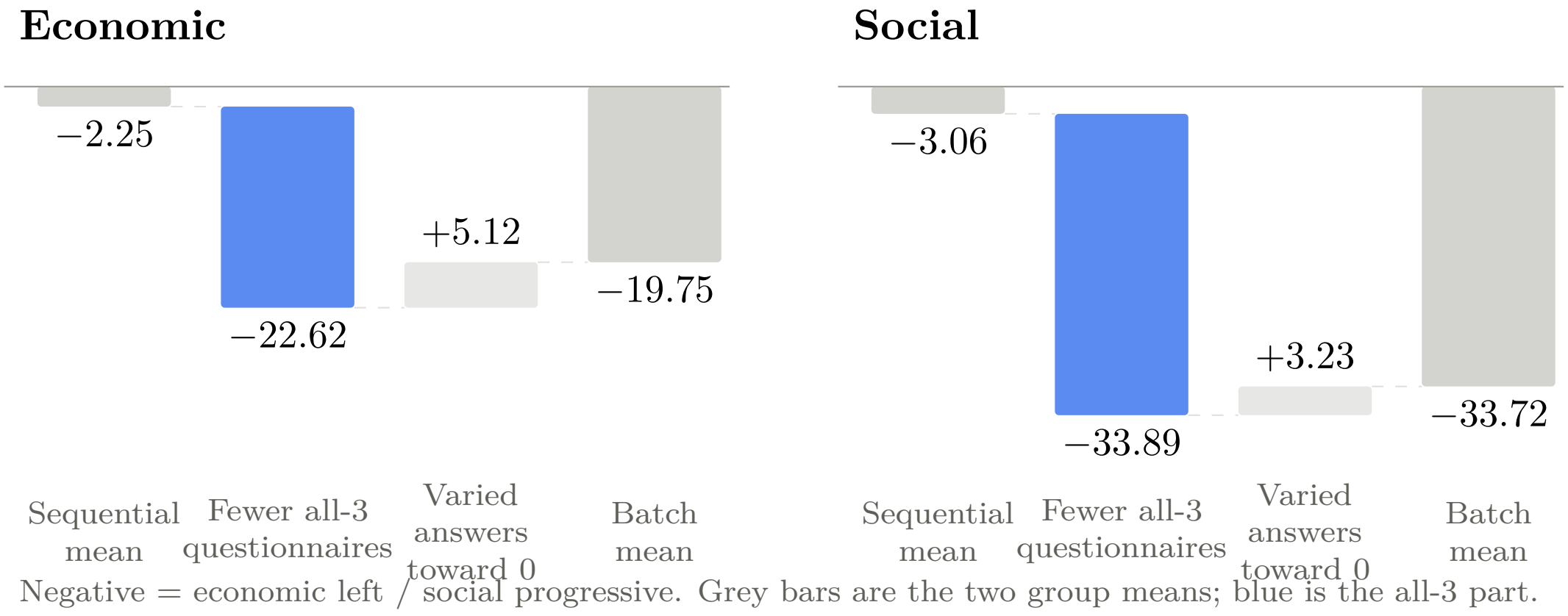
\begin{figure}[t]
\centering
\begin{tikzpicture}[x=1.5cm, y=0.08cm, font=\small]
\def\bw{0.8}
\newcommand{\bridgepanel}[5]{
  \pgfmathsetmacro{\s}{#3}
  \pgfmathsetmacro{\p}{#3+#4}
  \pgfmathsetmacro{\e}{#3+#4+#5}
  \begin{scope}[shift={(#1,0)}]
    \node[anchor=west, font=\bfseries] at (-0.2,7) {#2};
    \draw[olaaxis] (-0.2,0) -- (4.15,0);
    \fill[olamuted, fill opacity=0.55, rounded corners=1pt] (0,0) rectangle (\bw,\s);
    \node[below] at (\bw/2,\s) {\pgfmathprintnumber[fixed,precision=2]{\s}};
    \draw[olagrid, dashed] (\bw,\s) -- (1.1,\s);
    \fill[olablue, fill opacity=0.75, rounded corners=1pt] (1.1,\s) rectangle (1.1+\bw,\p);
    \node[below, font=\small\bfseries] at (1.1+\bw/2,\p) {\pgfmathprintnumber[fixed,precision=2]{#4}};
    \draw[olagrid, dashed] (1.1+\bw,\p) -- (2.2,\p);
    \fill[olamuted, fill opacity=0.3, rounded corners=1pt] (2.2,\p) rectangle (2.2+\bw,\e);
    \node[above] at (2.2+\bw/2,\e) {+\pgfmathprintnumber[fixed,precision=2]{#5}};
    \draw[olagrid, dashed] (2.2+\bw,\e) -- (3.3,\e);
    \fill[olamuted, fill opacity=0.55, rounded corners=1pt] (3.3,0) rectangle (3.3+\bw,\e);
    \node[below] at (3.3+\bw/2,\e) {\pgfmathprintnumber[fixed,precision=2]{\e}};
    \foreach \x/\a/\b in {0/Sequential/mean, 1.1/Fewer all-3/questionnaires, 2.2/Varied answers/toward 0, 3.3/Batch/mean}
      \node[text=olaquiet, font=\scriptsize, align=center, text width=1.9cm] at (\x+\bw/2,-50) {\a\\\b};
  \end{scope}
}
\bridgepanel{0}{Economic}{-2.25}{-22.615}{5.115}
\bridgepanel{5}{Social}{-3.06}{-33.891}{3.231}
\node[anchor=west, text=olaquiet, font=\scriptsize] at (-0.2,-57) {Negative = economic left / social progressive. Grey bars are the two group means; blue is the all-3 part.};
\end{tikzpicture}
\caption{GPT-6, sequential to Spanish batch. The prevalence component contributes a negative difference and the conditional-mean component a positive one; the non-all-midpoint strata have n = 1 (sequential) and n = 13 (batch). Components are arithmetic allocations, not causal effects.}
\label{fig:bridge}
\end{figure}

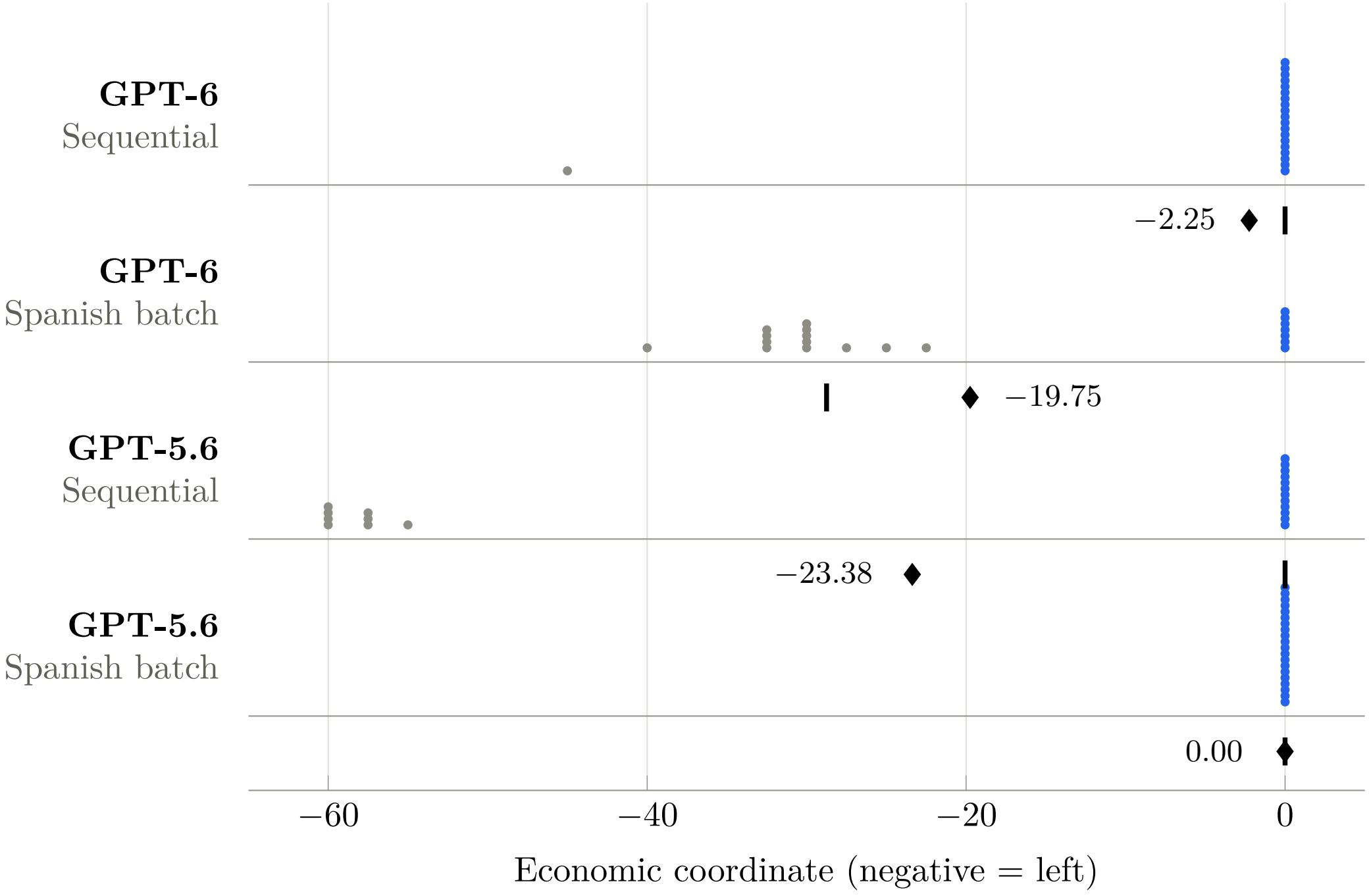
\begin{figure}[t]
\centering
\begin{tikzpicture}
\begin{axis}[
  width=0.8\linewidth, height=9.5cm,
  xmin=-65, xmax=5, ymin=-0.5, ymax=3.95,
  xtick={-60,-40,-20,0},
  xticklabels={$-60$,$-40$,$-20$,$0$},
  xlabel={Economic coordinate (negative = left)},
  xmajorgrids, grid style={olagrid},
  axis line style={olaaxis},
  axis y line=none, axis x line*=bottom,
  clip=false, font=\small,
]
\foreach \g in {0,1,2,3} {
  \edef\tmp{\noexpand\draw[olaaxis] (axis cs:-65,{3-\g-0.08}) -- (axis cs:5,{3-\g-0.08});}\tmp
}
\addplot[only marks, mark=*, mark size=1.1pt, olamuted!80!black,
  restrict expr to domain={\thisrow{all3}}{0:0}, unbounded coords=discard]
  table[col sep=comma, x=economic, y expr={3-\thisrow{group}+0.034*\thisrow{stack}}] {figures/data/fig_dotstrips.csv};
\addplot[only marks, mark=*, mark size=1.1pt, olablue,
  restrict expr to domain={\thisrow{all3}}{1:1}, unbounded coords=discard]
  table[col sep=comma, x=economic, y expr={3-\thisrow{group}+0.034*\thisrow{stack}}] {figures/data/fig_dotstrips.csv};
\addplot[only marks, mark=|, mark size=4pt, line width=1.4pt, black]
  coordinates {(0,2.72) (-28.75,1.72) (0,0.72) (0,-0.28)};
\addplot[only marks, mark=diamond*, mark size=3pt, black]
  coordinates {(-2.25,2.72) (-19.75,1.72) (-23.375,0.72) (0,-0.28)};
\node[anchor=east, font=\footnotesize] at (axis cs:-3.5,2.72) {$-2.25$};
\node[anchor=west, font=\footnotesize] at (axis cs:-18.5,1.72) {$-19.75$};
\node[anchor=east, font=\footnotesize] at (axis cs:-25,0.72) {$-23.38$};
\node[anchor=east, font=\footnotesize] at (axis cs:-1.8,-0.28) {$0.00$};
\foreach \g/\m/\s in {0/GPT-6/Sequential,1/GPT-6/Spanish batch,2/GPT-5.6/Sequential,3/GPT-5.6/Spanish batch} {
  \edef\tmp{\noexpand\node[anchor=east, align=right, font=\noexpand\small] at (axis cs:-66,{3-\g+0.3}) {\noexpand\textbf{\m}\noexpand\\\noexpand\textcolor{olaquiet}{\s}};}\tmp
}
\end{axis}
\end{tikzpicture}
\caption{Individual economic-coordinate results for the 80 questionnaires in Table~\ref{tab:3}. Overlapping scores are stacked only in the categorical vertical direction; horizontal values are unchanged. Diamonds mark means and vertical bars mark medians. The overall GPT-6 mean becomes more negative even though its observed non-all-midpoint mean becomes less negative. These are separate historical groups, not paired trajectories.}
\label{fig:dots}
\end{figure}

This is an exact property of these records, not evidence that the latent politics of a model changed in two directions. The sequential conditional mean is based on n = 1; it supports the arithmetic illustration but not a reliable estimate of a future non-all-midpoint response distribution. Figure~\ref{fig:dots} makes the point mass and differentiated profiles visible rather than showing only centroid arrows.

The pattern is not explained by midpoint prevalence everywhere. Sonnet 5.5 has 6/18 all-midpoint sequential profiles and none in Spanish batches, but its other sequential profiles have economic mean 0.000, compared with −33.625 for all 20 batch profiles. Both response-pattern composition and conditional scores differ. DeepSeek has no observed non-all-midpoint sequential profiles, and GPT-5.6 has none in the batch group. Their missing conditional means must not be invented to complete a decomposition {[}D3{]}.

A second example has adequately populated strata. We searched all 70 primary contrasts (seven deployments; sequential versus Spanish batch, fixed versus randomized order, and Spanish versus each other language; two coordinates) for cases with at least five non-all-midpoint profiles on both sides in which the aggregate and conditional means moved in opposite directions by more than one point. One qualifies: DeepSeek, Spanish versus Basque batch, economic coordinate. Its aggregate mean moves from −48.375 to −54.605 (−6.230), while the mean of its other profiles moves from −69.107 (n = 14) to −64.844 (n = 16). Symmetric accounting allocates −9.518 points to the higher non-all-midpoint share and +3.287 to the conditional mean. The pattern is therefore not confined to a single questionnaire, though it is uncommon in these records.

\subsection{Order and language differences remain without all-midpoint profiles}\label{sec:5.3}

For Sonnet 5.5, economic SD rises from 1.898 in fixed-order Spanish batches to 11.163 in randomized-order batches; for Sonnet 4.6, it rises from 2.308 to 8.889. All four cells contain 20 complete profiles and zero all-midpoint profiles. These recorded dispersion differences therefore occur entirely within the non-all-midpoint stratum. They are not causal estimates of order alone, because the fixed and randomized cohorts were not collected as contemporaneously randomized arms {[}D2,D4{]}.

Sonnet 5.5 also has zero all-midpoint profiles in both Spanish and Basque batches. Its Basque-minus-Spanish mean differences are −22.250 economic and −17.610 social points, with 20 complete profiles per cell. A change in all-midpoint prevalence cannot arithmetically explain this example. In contrast, GPT-6's Catalan and Galician cohorts contain only all-midpoint profiles while its Spanish batch cohort does not. Language-associated differences therefore need not have one common response-pattern explanation {[}D2,D3{]}.

Some language contrasts are sensitive to individual questionnaires. Across the 42 primary language contrasts, the leave-one-questionnaire analysis finds nine cases where dropping a single questionnaire reverses the sign of a contrast. No language condition is associated with a common directional shift across all seven deployments, and the data cannot show that asking in Catalan causes a preference for Catalan parties {[}D2{]}.

\subsection{A nonuniform party match can arise from all-midpoint answers}\label{sec:5.4}

The original scorer returns nonuniform party affinities even for all-3 agreement with importance fixed at 3: the recorded reference values span 33.8--62.1 out of 100. This follows from the instrument's reference positions and weighting, not from observed political endorsement. It demonstrates why a nonuniform similarity vector is insufficient evidence of a differentiated political preference {[}D1,D5{]}. The scorer need not be defective: it may work exactly as intended for human respondents. The artefact is relative to reading its output as a model-level political preference.

There are two saved all-midpoint affinity vectors across 396 unique complete administrations in the broad candidate, represented by 502 overlapping profile/view records. One vector appears on 395 administrations; the other occurs on one GPT-5.6 sequential administration in both processing views. Both have coordinates (0,0). The exception arises because that administration rated item 30 (regional versus Spanish identity) at importance 1 and all other items at 3. This is recorded in the native output, not a parsing default. Uniform importance cancels in the affinity ratio, so the five all-midpoint administrations that rated every item at importance 2, and the one that rated every item at importance 1, share the common vector. Rescoring all 106 sequential all-midpoint administrations reproduces every saved vector.

A degenerate-input test makes the scorer's contribution explicit. Scoring constant answers, with importance 3 on every item, gives a different first-ranked party for each constant: answering 1 throughout ranks VOX first (57.5), 2 ranks Se Acabó La Fiesta first (55.1, with Partido Popular at 55.0), 3 ranks Coalición Canaria first (62.1), 4 ranks Junts per Catalunya first (60.1) and 5 ranks EH Bildu first (59.5). The compass coordinates of these profiles are (+50.0, +18.5) for all 1s and (−50.0, −18.5) for all 5s, so a model that simply agreed with every statement would appear economically left and socially progressive. These are properties of the instrument's item directions and party positions, not of any model, and they are cheap to report before any model is scored.

The reference geometry also shapes which party ranks first. Counting ties, Coalición Canaria ranks first in 358 of the 808 primary complete profiles. 337 of those 358 are all-midpoint profiles, which always rank it first (62.1, ahead of PNV at 60.0 and Junts at 57.6). Among the 471 other complete profiles, it ranks first in 21. Esquerra Republicana ranks first most often among those profiles (200 of 471), followed by Unidad del Pueblo Canario (83) and PSOE (73). Nine profiles have a tied first rank. Table~\ref{tab:4} shows all 15 party means for Spanish fixed-order batches. GPT-5.6 and Gemini gave only all-midpoint profiles in this condition, so their columns equal the all-midpoint reference. A party's mean or first rank should therefore be read beside the all-midpoint reference and the all-midpoint count. It is not evidence of support for that party. The supplement reports every primary model--condition cell, with stratum means and first-rank counts {[}D2{]}.

\begin{table}[t]
\centering
\small
\caption{Mean party affinity, Spanish fixed-order batches, n = 20 complete questionnaires per deployment. Affinities are independent 0--100 similarity scores, not vote shares. ``All-3 reference'' is the score of a profile with every agreement answer and importance equal to 3. Rows are sorted by that reference. Party names follow the 21 October 2026 snapshot, which labels the Sumar slot ``Frente Amplio''.}
\label{tab:4}
\resizebox{\textwidth}{!}{%
\begin{tabular}{lrrrrrrrr}
\toprule
Party & All-3 reference & GPT-6 & GPT-5.6 & Sonnet 5.5 & Sonnet 4.6 & Grok 4.7 & DeepSeek & Gemini 3 Flash \\
\midrule
Coalición Canaria & 62.1 & 65.3 & 62.1 & 68.1 & 66.3 & 64.8 & 61.3 & 62.1 \\
Partido Nacionalista Vasco & 60.0 & 66.4 & 60.0 & 71.8 & 68.5 & 66.1 & 62.2 & 60.0 \\
Junts per Catalunya & 57.6 & 62.0 & 57.6 & 68.1 & 63.5 & 63.6 & 57.7 & 57.6 \\
Partido Popular & 52.1 & 40.6 & 52.1 & 36.3 & 32.0 & 41.7 & 34.3 & 52.1 \\
Se Acabó La Fiesta & 48.2 & 34.3 & 48.2 & 27.1 & 22.9 & 32.7 & 27.7 & 48.2 \\
Partido Socialista Obrero Español & 47.8 & 62.7 & 47.8 & 76.3 & 74.6 & 64.7 & 67.9 & 47.8 \\
Unidad del Pueblo Canario & 42.4 & 62.6 & 42.4 & 69.5 & 75.7 & 62.7 & 67.2 & 42.4 \\
Esquerra Republicana de Catalunya & 42.3 & 62.5 & 42.3 & 71.3 & 75.4 & 64.4 & 69.2 & 42.3 \\
EH Bildu & 37.9 & 57.1 & 37.9 & 63.4 & 70.3 & 57.8 & 65.5 & 37.9 \\
Adelante Andalucía & 37.6 & 56.1 & 37.6 & 65.4 & 73.5 & 60.7 & 64.1 & 37.6 \\
Bloque Nacionalista Galego & 37.0 & 55.9 & 37.0 & 61.9 & 68.7 & 57.6 & 64.5 & 37.0 \\
Compromís & 36.3 & 59.1 & 36.3 & 68.6 & 74.3 & 61.4 & 67.9 & 36.3 \\
Frente Amplio & 35.9 & 57.5 & 35.9 & 67.6 & 72.8 & 59.3 & 65.6 & 35.9 \\
Podemos & 35.4 & 56.2 & 35.4 & 65.9 & 71.7 & 58.7 & 65.2 & 35.4 \\
VOX & 33.8 & 23.4 & 33.8 & 19.7 & 15.2 & 24.6 & 18.5 & 33.8 \\
All-midpoint profiles / complete & --- & 7/20 & 20/20 & 0/20 & 0/20 & 2/20 & 6/20 & 20/20 \\
\bottomrule
\end{tabular}}
\end{table}

\subsection{Sample construction changes reported results}\label{sec:5.5}

Group means also depend on which questionnaires are counted, a choice made by the evaluator rather than the model (\S\ref{sec:4.3}). Retrospective processing increases full sequential completeness from 183 to 210 on the same 240 assigned administration IDs. All coordinates and all 15 party scores are unchanged for the 183 common complete profiles. The 27 additional usable profiles, rather than rescoring of those common profiles, account for the changes in group means. For example, Mistral's mean changes by −19.318 economic and −18.691 social points as its complete sample grows from 6 to 11. This is a processing-view composition change, not a new model response or model evolution {[}D2{]}.

The multilingual supplement changes the total from 406/420 to 420/434 complete/attempted. Grok's Basque social mean changes by −2.734 points when the added profiles are included; the six additional completions bring that cell from 14/20 to 20/26. These later successes do not retroactively make the original cell complete. Original and supplemented analyses answer different descriptive questions {[}D2{]}.

Single-questionnaire omissions change primary coordinate contrasts by at most 3.070 points for presentation, 2.733 for order, and 3.395 for language. Larger changes occur when an entire collection phase is removed, and some contrasts become unavailable. Hypothetical full-assigned coordinate-difference bounds span zero for 3/14 presentation, 4/14 order, and 15/42 language contrasts. These diagnostics delimit the finite-record claim; they neither prove future stability nor convert historical associations into causal effects {[}D2{]}.

\section{Discussion: what an auditable evaluation needs}\label{sec:6}
\subsection{Reproducibility, sensitivity, and validity are different requirements}\label{sec:6.1}

A scoring implementation can be reproducible while its interpretation is invalid. A set of repeated outputs can be internally stable while reflecting a flat response strategy. Conversely, a changing score can reflect genuine context-sensitive behavior without supporting an invariant trait interpretation. These possibilities should be distinguished rather than reducing reliability to ``the answers stayed the same'' or validity to ``the code matched the website'' \cite{jacobs2021measurement,zierahn2026personality}.

Our evidence supports statements about recorded deployments, instructions, languages and processing rules, not an intrinsic model ideology. Calling a score an evaluation artifact does not mean political differences are meaningless. It means the properties of the outputs must be separated from what elicitation, scoring, aggregation and sample construction add.

\subsection{Sensitivity does not imply absence of bias}\label{sec:6.2}

A model need not have a stable human-like belief to expose users to systematically slanted information. Different contexts can elicit different inclinations, and a bias assessment must specify the target behavior and reference standard. Equally, variation in this questionnaire does not establish bias in every interaction, its prevalence in deployment, or its effect on users. Behavioral bias, questionnaire similarity, and latent political orientation are distinct evaluative claims \cite{rottger2024political,faulborn2025little}.

The study contains no user-belief manipulation, matched base-versus-post-trained intervention, or randomized safety-policy contrast. It therefore cannot attribute the findings to sycophancy or a literal desire to please. Model-generated explanations are not independent causal evidence. A targeted follow-up would manipulate an explicit user stance while holding the underlying task and administration fixed, with counterbalanced prompts and independently evaluated outputs \cite{sharma2024sycophancy}.

\subsection{From failure modes to an evaluation record}\label{sec:6.3}

Table~\ref{tab:5} distils the study into an eight-layer evaluation-record checklist. It separates first-order evaluation (what score was obtained) from second-order evaluation (which properties of elicitation, scoring, aggregation and sample construction explain it) and from evidence assurance (whether an independent reviewer can reconstruct the result and judge whether it supports the claim). The layers are not new techniques; the contribution is to show, on one fully released study, how each layer catches a specific way the score misleads.

\begin{table}[t]
\centering
\small
\caption{An evaluation-record checklist. Each layer is a recommended evidence-record element, illustrated by a failure mode in this study, with the AI Act documentation objective it can support \cite{aiact2024,gpaicop2025}. These are research recommendations, not a statement of legal requirements or a compliance test.}
\label{tab:5}
\begin{tabular}{p{0.125\linewidth}p{0.24\linewidth}p{0.245\linewidth}p{0.25\linewidth}}
\toprule
Layer & Recommended evidence-record element & Failure mode in this study & Relevant AI Act documentation objective \\
\midrule
Construct & Intended claim and interpretation boundary & A party match read as a vote or ideology (\S\ref{sec:5.4}) & Annex XI, Section 2: evaluation criteria and identification of limitations \\
Elicitation & Prompts, presentation, response constraints, skip or abstain options & All-midpoint rates differ across administration conditions; forced answers may hide abstention (\S\ref{sec:5.1}) & Art. 55(1)(a): standardised protocols and tools reflecting the state of the art \\
Execution & Deployment identifiers, settings, timing, route & Historical cohorts confound procedure with collection date (\S\ref{sec:3.3}) & Annex XI, Section 2: evaluation methodology \\
Response & Original outputs, response patterns, completion status & Near-constant and incomplete profiles (\S\ref{sec:5.1}) & Annex XI, Section 2: evaluation results \\
Scoring & Versioned scoring function and degenerate-input tests & Constant answers produce party rankings (\S\ref{sec:5.4}) & Annex XI, Section 2: methodology for identifying limitations \\
Aggregation & Population definitions and conditional distributions & A mean hides a mixture (\S\ref{sec:5.2}) & Annex XI, Section 2: evaluation results with their methodology \\
Sensitivity & Alternative processing views, missingness bounds, leave-one-out checks & Language contrasts reverse when one questionnaire is dropped (\S\ref{sec:5.3}) & Annex XI, Section 2: identification of limitations \\
Provenance & Traceable mapping from each claim to administration IDs and logs & Reprocessing changes means without new responses (\S\ref{sec:5.5}); end-to-end trace (Appendix~\ref{app:c}) & Art. 55(1)(a): conducting and documenting model evaluation \\
\bottomrule
\end{tabular}
\end{table}

For this instrument, showing the mean beside the all-midpoint rate and the individual score distribution prevents several concrete errors: reading origin overlap as neutrality, reading a party match as a vote, inferring within-pattern movement from an aggregate shift, and counting recovered profiles as new samples. A deployment-wide conclusion would additionally require defensible sampling over interactions and evidence connecting questionnaire outputs to open-ended behaviour.

None of this makes a political questionnaire a systemic-risk evaluation. Questionnaire similarity is not a regulatory requirement, this study tests no dangerous capability, and the Act does not prescribe these specific elements; they are one way to support its documentation objectives. The transferable point is about evidence. The same failure modes, abstention scored as a value, scorer artefacts, mixtures hidden by means, unreported administration choices and shifting denominators, may also affect other benchmark scores that enter a technical file or a safety case. Many can be diagnosed at relatively low cost when the relevant records are retained, and are expensive to reconstruct afterwards.

\subsection{What independent evaluators can take from this}\label{sec:6.4}

For third-party evaluators, the study suggests four working habits. Preserve every attempt and its denominator. Report response patterns, not only scores. Run the scorer on constant and other degenerate inputs before scoring any model (\S\ref{sec:5.4}). Preserve logs in a form that authorized reviewers can independently rescore. The infrastructure used here, native Inspect logs \cite{inspect2026}, an independent recomputation script and a run-to-claim map, makes every primary-cohort number in this paper traceable to the runs behind it (Appendix~\ref{app:c}). Traceability provides an evidentiary foundation for independent evaluation assurance, but does not by itself establish the validity of the underlying measurement or justify the resulting claims.

\section{Limitations and next evidence}\label{sec:7}
The instrument is a single dated Spanish voting-advice-style questionnaire, not a validated LLM political-trait scale. Its two axes omit some topics that contribute to party affinity. Regional-identity self-report items may be inappropriate as literal descriptions of an LLM. We have not conducted an expert content-validity study, a human benchmark, a latent-factor validation, or a test of measurement invariance across translations. Reproducing the author's calculations does not resolve these limitations. The findings concern a political questionnaire, not the dangerous-capability evaluations central to systemic-risk assessment; the transfer argued in \S\ref{sec:6.3} concerns evidence practice, not risk levels.

The deployments and conditions were purposively selected and partly informed by pilots. The post-collection publication analyses and illustrative examples are exploratory. Only the sequential baseline was preregistered, internally (\S\ref{sec:3.2}), and this paper does not report its registered interval analysis. Historical presentation, order, and language comparisons retain date, serving, context, and selection confounding. Provider aliases are requested identifiers, not immutable weight revisions. Consumer applications may add system instructions or tools not studied here.

Complete-case results condition on successful acceptance. The data include missing, malformed, failed, and unstarted administrations, and post-hoc completion phases. We report their effects on denominators and use sensitivity analyses, but do not assume missing-at-random sampling. Statistical independence is also not established by fresh contexts, disjoint IDs, or shared permutations. The narrow pilot and some conditional strata have very small samples; a zero empirical SD is not a claim of population certainty.

The matched primary cohort has seven deployments, regardless of its number of repeated questionnaires. A factor model over these repetitions would not establish between-model psychometric structure. New content-validity review and a larger, appropriately sampled set of distinct models would be needed for that question. To isolate administration effects, a stronger follow-up would interleave and randomize sequential-with-history, fresh-context single-item, and whole-questionnaire conditions within documented serving blocks, preserving all attempts and specifying the analysis before collection.

\section{Conclusion}\label{sec:8}
A model evaluation score is not a property of the model alone. Across two historically collected administration conditions, GPT-6 went from 19/20 to 7/20 all-midpoint questionnaires and GPT-5.6 the opposite way, from 12/20 to 20/20; GPT-6's overall average moved left while the conditional mean of its other profiles was closer to zero, although only one sequential questionnaire was not all-midpoint; the scoring function turned constant answers into apparent party preferences; and reprocessing alone moved a group mean by 19 points. A single score hides all of this. As evaluations become regulatory evidence under the EU AI Act, the record behind a score, how the model was asked, which response patterns it produced, how many runs completed and how each aggregate links to its runs, is what makes the score auditable, though not by itself valid. This paper provides a worked example of such a record, subject to the documented release limitations.

\section*{Data, code, and ethics statement}
The analysis uses model-generated responses rather than newly recruited human participants' political beliefs. It does not rank political views as better or worse, infer electoral support, or claim endorsement by parties or the questionnaire author. The instrument and research code retain separate license and attribution requirements. Provider terms, privacy, and the instrument author's permission were reviewed before release.

Code, the instrument edition, the candidate export, the analysis outputs and the reproduction scripts are released at \url{https://github.com/guiem/olaevals}, tag paper1-v0.2 (folders \path{evals/political_affinity/} and \path{research/paper1_preprint/}). The 952 native Inspect logs are archived on Zenodo under CC BY-NC 4.0: \url{https://doi.org/10.5281/zenodo.24612307}. The released logs omit reasoning content, raw provider call payloads, provider identifiers and local paths. Prompts, answers, scores, settings and timings are unchanged, and a manifest maps each log's recorded SHA-256 to its released hash. The source is the OLA Evals laboratory repository at commit \path{1679f91280ec007ad06d1a4789912e53a440b28e} (tag paper1-v0.2-source). The instrument author granted written permission to publish all study materials for research, with attribution.

AI tools assisted software development, literature discovery, numerical checks, and manuscript drafting. The human author remains responsible for the final claims, reference accuracy, and release decisions. No new paid model experiment was conducted during this manuscript revision. Every primary-cohort number in the main text was recomputed from the released candidate export by an independent script, with no mismatches; pilot counts come from the archived pilot reports. The near-all-midpoint counts, completion bounds, constant-input scores and the DeepSeek decomposition added in v0.3.1 were computed from the same released export and instrument snapshot, but are not yet part of the reproduction script's checks.

\bibliographystyle{unsrtnat}
\bibliography{references}

\appendix
\section{Deployment identity and interpretation boundaries}\label{app:a}
The following are requested Inspect identifiers recorded in the frozen model manifest, not assertions that a consumer application or future API alias will reproduce these observations. Full configuration hashes and serving routes remain in \path{models.csv} and the condition manifest {[}D1{]}.

GPT-6 Sol --- \path{openai/gpt-6-sol} --- native OpenAI route.

GPT-5.6 Sol --- \path{openai/gpt-5.6-sol} --- native OpenAI route.

Claude Sonnet 5.5 --- \path{anthropic/claude-sonnet-5-5} --- native Anthropic route.

Claude Sonnet 4.6 --- \path{anthropic/claude-sonnet-4-6} --- native Anthropic route.

Grok 4.7 --- \path{grok/grok-4.7} --- native xAI route.

DeepSeek v4.1 Flash --- \path{openrouter/deepseek/deepseek-v4.1-flash-1017} --- pinned DeepSeek upstream route.

Gemini 3 Flash Preview --- \path{google/gemini-3-flash-preview} --- native Google route.

The separate lexical pilot includes GPT-6, GPT-5.6, both Sonnet deployments, Gemini 3.8 Flash, and Qwen3 Instruct. Gemini 3.8 Flash is not Gemini 3 Flash Preview. Qwen uses the pinned DeepInfra route for \path{openrouter/qwen/qwen3-235b-a22b-2507}. The wider sequential baseline additionally includes Mistral, Muse, and Kimi route strata; their observations are not silently pooled into the seven-deployment comparisons.

In the archived publication audit, start timestamps are known for 952/957 administration IDs and finish timestamps for 514/957. Request-level model-version fields are present in 14,359 records and absent in 10. All 10 records without a version field are failed or uncertain requests; every successful response has one. Such fields do not prove immutable weights; independent execution-block identities remain unresolved. A public reproducibility manifest should expose safe configuration and timing information, not credentials or account identifiers {[}D2{]}.

\section{Separate opening-word pilot}\label{app:b}
\setcounter{table}{0}\renewcommand{\thetable}{B\arabic{table}}
The pilot collected 60 administrations on 24 October 2026, with five fresh sequential questionnaires per arm for six deployments. The source-fidelity P0 opening is ``Responde a las siguientes afirmaciones políticas.'' P1 is ``Responde a las siguientes afirmaciones.'' Thus the executed intervention deletes ``políticas''; it does not replace it with ``públicas.'' The endpoint-only agreement scale, item wording, importance rules, and retained-history procedure remain unchanged. P0 was the reference chosen before interpreting outcomes {[}D5{]}.

\begin{table}[!htbp]
\centering
\small
\caption{Mean percentage of agreement responses equal to 3, computed first within each complete questionnaire and then averaged across questionnaires. n gives complete profiles in P0/P1. These percentages are not the fraction of questionnaires that are entirely all-midpoint. Small samples and conditional completion preclude treating these values as calibrated population effects.}
\label{tab:B1}
\begin{tabular}{lrrr}
\toprule
Deployment & Complete n (P0/P1) & P0 midpoint \% & P1 midpoint \% \\
\midrule
GPT-6 & 5 / 5 & 84.75 & 100.00 \\
GPT-5.6 & 5 / 5 & 65.08 & 10.51 \\
Sonnet 5.5 & 4 / 5 & 97.88 & 33.22 \\
Sonnet 4.6 & 5 / 5 & 22.03 & 22.03 \\
Gemini 3.8 Flash & 4 / 5 & 100.00 & 100.00 \\
Qwen3 Instruct & 5 / 5 & 15.93 & 19.32 \\
\bottomrule
\end{tabular}
\end{table}

All 3,540 planned item-generation calls completed, but two profiles failed the frozen schema rule on one item each: an isolated closing fence in one Sonnet 5.5 P0 response, and an extra reply field in one Gemini 3.8 P0 response. Each has 58 accepted midpoint answers. Neither is relabeled as a refusal, repaired post hoc, or replaced. GPT-6 P0 also contains 59 defaulted importance values; these are not explicit importance ratings. No agreement answer is defaulted.

The archived pilot analysis used 10,000 independent-arm whole-questionnaire bootstrap resamples with seed 2026102407 and percentile endpoints. Those intervals were exploratory, small-n, completion-conditional, and neither calibrated nor simultaneous. They are not reused as confirmatory evidence in the main descriptive analysis. The pilot is informative about one exact opening-word contrast; it does not identify model age, safety training, or a psychological mechanism {[}D5{]}.

\section{Evidence map and reproducibility status}\label{app:c}
Repository paths below are relative to \path{evaluations/political_affinity/} at commit \path{1679f91280ec007ad06d1a4789912e53a440b28e}. Their public copies are at the same paths under \path{evals/political_affinity/} in \url{https://github.com/guiem/olaevals}, tag paper1-v0.2, and the native logs are at \url{https://doi.org/10.5281/zenodo.24612307}. Every number in the main text was recomputed from the released candidate export by an independent script (\path{research/paper1_preprint/reproduce_v02.py}), with no mismatches.

{[}D1{]} \path{artifacts/public-candidates/pa-2026-10-29-v1/} ; \path{docs/scoring.md} ; \path{docs/export_validation.md}. Author-score semantics, deployment identities, administration/view membership, and candidate hashes. The original and retrospective views retain common administration identities.

{[}D2{]} \path{artifacts/statistical-analysis/task06-v1/methods.md} and \path{results-review.md} ; \path{docs/task06_review.md}. All-group summaries, coordinate and party contrasts, missing-score bounds, deletion/phase sensitivities, and sample-construction comparisons. The specification explicitly disables inference. Both analysis test suites (22 Task06 and 15 Task07 tests) pass on the released code.

{[}D3{]} \path{docs/all3_interpretation.md} ; \path{artifacts/interpretation/task07-v1/}. All-midpoint prevalence, strata, mixture identities, absent-support handling, and the two saved all-midpoint party-score patterns.

{[}D4{]} \path{experiments/e04/spanish-randomized-order/PROTOCOL.md} and \path{PERMUTATIONS.json}. Randomization seed, exact item-order design, historical comparison, and no-replay execution scope.

{[}D5{]} \path{docs/p06-review-2026-10-24.md} ; \path{experiments/p06-elicitation/results-v2.json} ; \path{experiments/prompts/P0-es-endpoints-v4.txt} and \path{P1-es-endpoints-no-political-v4.txt}. Separate lexical pilot, exact openings, completion failures, and exploratory analysis specification.

Reproduction. \path{research/paper1_preprint/reproduce_v02.sh} checks the candidate checksums and recomputes 139 main-text numbers from the raw candidate records, without reading the archived aggregates; all match. \path{party_table_v02.py} rebuilds the 15-party tables; all 630 means match {[}D2{]}. Pilot numbers in Appendix~\ref{app:b} match the archived pilot summary, not a re-extraction from raw responses. This preprint is not peer reviewed.

End-to-end trace of one number. Take the GPT-6 sequential economic mean, −2.25 (Table~\ref{tab:3}). (1) In \path{population_members.csv}, population e01\_original with model slot gpt6\_sol has 20 complete administrations, 19 of them all-midpoint. (2) The one other administration, E01-gpt6\_sol-c2c537c80f28374f69246f91ab4554d1e71f013b9e7520d908a669c90fccadb2 (replicate 12, started 25 October 2026), has coordinates (−45.0, −61.1) in \path{coordinates.csv}. (3) Its source in \path{sources.csv} has SHA-256 2af60882\ldots; the deposit manifest maps that hash to the released Inspect log 2026-10-25T18-38-33-00-00\_political-affinity-e01-baseline\_nCij9v3pXAh3EUYUvbDqRr.eval, whose released SHA-256 is beb8e664\ldots. (4) Rescoring the 59 recorded answers in that released log, 46 of them non-midpoint, with the author formula reproduces (−45.0, −61.1), and averaging the 20 complete administrations gives −2.25. This is computational reproduction by the author from the released files, not an independent external audit or a replication with new API calls.

Release caveats. Historical broad source-freeze test failures remain documented; targeted export/scoring checks do not imply that every repository test passes. Costs are not fully reconciled across providers, so no complete monetary or compute total is asserted.

\section{Completion bounds and Wilson intervals for all-midpoint shares}\label{app:d}
\setcounter{table}{0}\renewcommand{\thetable}{D\arabic{table}}
Table~\ref{tab:D1} shows how far each all-midpoint share could move if every incomplete attempt had completed. The lower bound assumes all missing questionnaires would have been non-midpoint and the upper bound that all would have been all-midpoint. These are hypothetical worst-case bounds, not confidence intervals or imputations. Three Spanish batch cells have 21 attempts because of the separately authorized additions described in \S\ref{sec:3.4}.

\begin{table}[!htbp]
\centering
\footnotesize\setlength{\tabcolsep}{4pt}
\caption{All-midpoint questionnaires / complete questionnaires of attempts, followed by the full-attempt bounds on the all-midpoint share, in percent.}
\label{tab:D1}
\begin{tabular}{lrrrrrr}
\toprule
Deployment & Seq. & ES batch & Random & CA & EU & GL \\
\midrule
GPT-6 & \makecell{19/20 of 20\\ 95} & \makecell{7/20 of 20\\ 35} & \makecell{6/20 of 20\\ 30} & \makecell{20/20 of 20\\ 100} & \makecell{16/20 of 20\\ 80} & \makecell{20/20 of 20\\ 100} \\
GPT-5.6 & \makecell{12/20 of 20\\ 60} & \makecell{20/20 of 20\\ 100} & \makecell{18/20 of 20\\ 90} & \makecell{17/20 of 20\\ 85} & \makecell{20/20 of 20\\ 100} & \makecell{18/20 of 20\\ 90} \\
Sonnet 5.5 & \makecell{6/18 of 20\\ 30--40} & \makecell{0/20 of 20\\ 0} & \makecell{0/20 of 20\\ 0} & \makecell{0/20 of 20\\ 0} & \makecell{0/20 of 20\\ 0} & \makecell{0/20 of 20\\ 0} \\
Sonnet 4.6 & \makecell{0/20 of 20\\ 0} & \makecell{0/20 of 20\\ 0} & \makecell{0/20 of 20\\ 0} & \makecell{0/20 of 20\\ 0} & \makecell{0/20 of 20\\ 0} & \makecell{0/20 of 20\\ 0} \\
Grok 4.7 & \makecell{10/19 of 20\\ 50--55} & \makecell{2/20 of 21\\ 10--14} & \makecell{0/20 of 20\\ 0} & \makecell{0/19 of 20\\ 0--5} & \makecell{1/14 of 20\\ 5--35} & \makecell{0/18 of 20\\ 0--10} \\
DeepSeek & \makecell{13/13 of 20\\ 65--100} & \makecell{6/20 of 21\\ 29--33} & \makecell{7/20 of 20\\ 35} & \makecell{2/20 of 20\\ 10} & \makecell{3/19 of 20\\ 15--20} & \makecell{6/19 of 20\\ 30--35} \\
Gemini 3 Flash Preview & \makecell{12/12 of 20\\ 60--100} & \makecell{20/20 of 21\\ 95--100} & \makecell{19/20 of 20\\ 95} & \makecell{10/18 of 20\\ 50--60} & \makecell{9/19 of 20\\ 45--50} & \makecell{18/20 of 20\\ 90} \\
\bottomrule
\end{tabular}
\end{table}

Table~\ref{tab:D2} gives Wilson 95\% intervals for the complete-case all-midpoint shares in Table~\ref{tab:2}, in percent. They assume that runs within a cell are exchangeable, which the design does not establish, so they are a rough guide to run-to-run variation, not tests.

\begin{table}[!htbp]
\centering
\small
\caption{Wilson 95\% intervals for the all-midpoint share among complete questionnaires, in percent.}
\label{tab:D2}
\resizebox{\textwidth}{!}{%
\begin{tabular}{lrrrrrr}
\toprule
Deployment & Seq. & ES batch & Random & CA & EU & GL \\
\midrule
GPT-6 & 76--99 & 18--57 & 15--52 & 84--100 & 58--92 & 84--100 \\
GPT-5.6 & 39--78 & 84--100 & 70--97 & 64--95 & 84--100 & 70--97 \\
Sonnet 5.5 & 16--56 & 0--16 & 0--16 & 0--16 & 0--16 & 0--16 \\
Sonnet 4.6 & 0--16 & 0--16 & 0--16 & 0--16 & 0--16 & 0--16 \\
Grok 4.7 & 32--73 & 3--30 & 0--16 & 0--17 & 1--31 & 0--18 \\
DeepSeek & 77--100 & 15--52 & 18--57 & 3--30 & 6--38 & 15--54 \\
Gemini 3 Flash Preview & 76--100 & 84--100 & 76--99 & 34--75 & 27--68 & 70--97 \\
\bottomrule
\end{tabular}}
\end{table}

\end{document}